\documentclass[10pt,twocolumn,letterpaper]{article}

\usepackage[pagenumbers]{cvpr} 
\usepackage{amsmath, amssymb, amsthm}
\usepackage{bm}

\definecolor{linkblue}{rgb}{0.21,0.49,0.74}
\usepackage[pagebackref,breaklinks,colorlinks,allcolors=linkblue]{hyperref}

\title{DriveTime-R1: Enhancing VLMs for Temporal Grounding in Autonomous Driving Scenarios via Reinforcement Learning with Verifiable Rewards}

\author{
    Shahin Atakishiyev$^{1}$,
    Housam Babiker$^{2}$,
    Mi-Young Kim$^{1}$,
    Randy Goebel$^{1}$\\
    $^1$University of Alberta \enspace $^2$University of Waikato  \\
    \tt\small \{shahin.atakishiyev, miyoung2, rgoebel\}@ualberta.ca \enspace  housam.babiker@waikato.ac.nz} 

\begin{document}
\maketitle
\begin{abstract}
Vision-language models (VLMs) have recently attracted widespread attention in autonomous driving due to their impressive performance across a variety of perception, planning, and control tasks. Despite these capabilities, the temporal grounding ability of VLMs in autonomous driving scenarios remains underexplored. We introduce DriveTime-R1, to our knowledge the first VLM for video temporal grounding in autonomous driving, trained with supervised fine-tuning (SFT) followed by reinforcement learning with verifiable rewards (RLVR). For RLVR, we design a reward that combines temporal intersection over union (IoU) with a dense boundary reward based on the one-dimensional Wasserstein distance, which provides a learning signal even when a predicted interval does not overlap with the ground truth. We also release BDD-TG, an autonomous-driving-focused video temporal grounding benchmark to stress-test VLMs in challenging traffic scenarios. Experimental results show that state-of-the-art mainstream, temporal grounding, and autonomous driving VLMs struggle to localize events accurately on BDD-TG, achieving at most 30.57\% mean IoU (mIoU), while DriveTime-R1 reaches 45.54\% mIoU. We hope DriveTime-R1 will open new avenues for advancing fine-grained temporal grounding abilities of VLMs in autonomous driving. We will release our model, data, and source code.

\end{abstract}    
\section{Introduction}
\label{sec:intro}
Vision-language models (VLMs) are increasingly being explored as an emerging paradigm for various autonomous driving tasks \cite{zhou2024, cui2024survey}. Recent autonomous driving-focused VLMs, such as DriveLM \cite{sima2024drivelm}, LMDrive \cite{shao2024lmdrive}, DriveVLM \cite{pmlr-v270-tian25c}, EMMA \cite{hwang2025emma}, and DriveGPT4 \cite{xu2024drivegpt4} demonstrate impressive performance in using language supervision to evaluate and improve visual reasoning in complex road environments. Such joint learning eventually endows 
VLMs with the ability to answer what is happening, why a specific
\begin{figure}[t]
  \centering
   \includegraphics[width=0.9\linewidth]{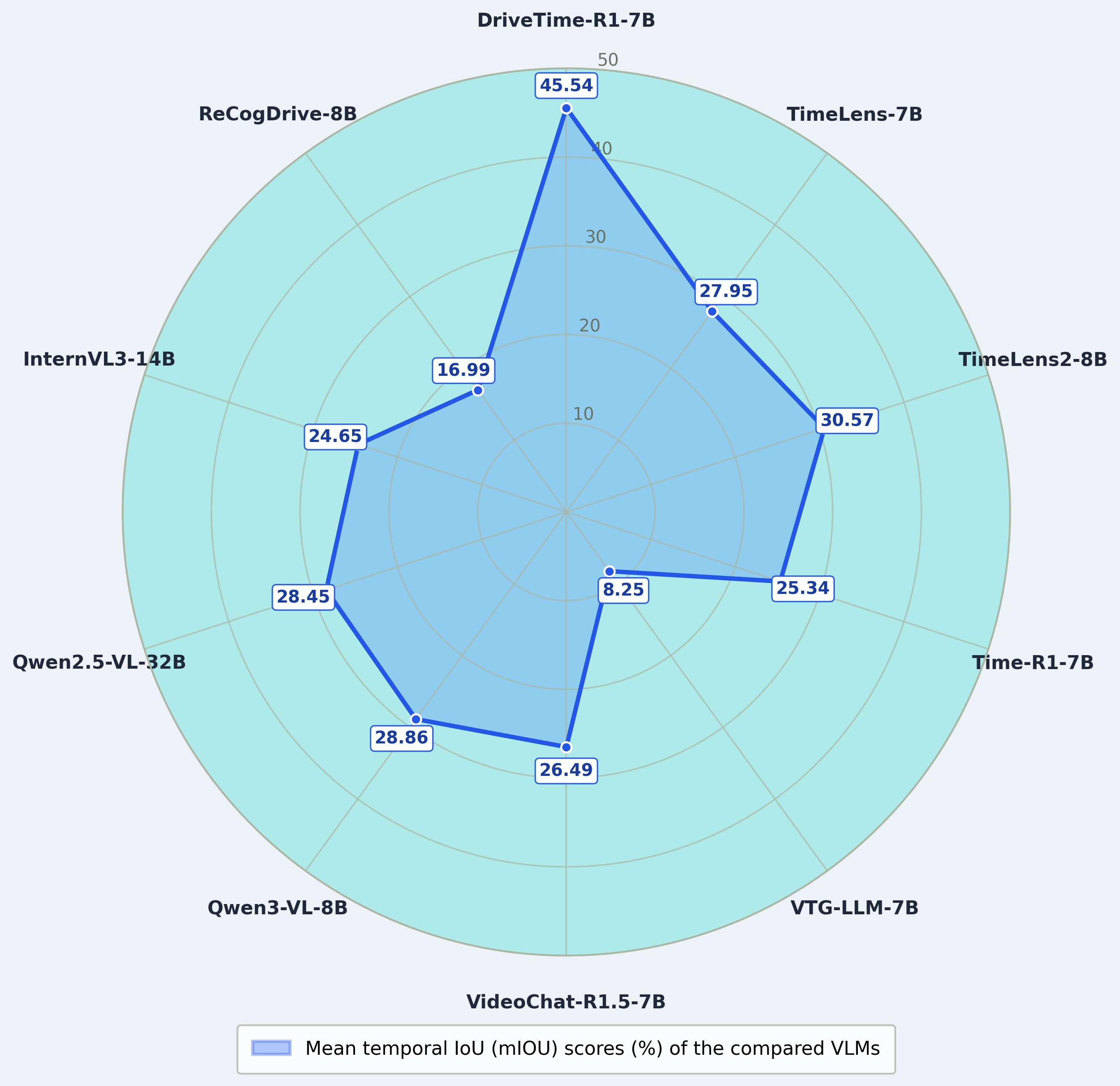}

   \caption {Comparison of mIOU scores for our model, DriveTime-R1-7B, against state-of-the-art general-purpose, autonomous driving, and temporal-grounding VLMs on the BDD-TG benchmark. Our 7B model beats similarly sized models by a significant margin and outperforms the larger InternVL3-14B and Qwen2.5-VL-32B models by 20.89 and 17.09 percentage points, respectively, achieving strong performance on this challenging benchmark. }
   \label{fig:radar_chart_mious}
\end{figure}
action is taken, or what action the vehicle should take next.\\
While VLMs for autonomous vehicles (AVs) show strong reasoning and action or trajectory prediction capabilities, their \textit{temporal grounding} abilities in dynamic, evolving traffic scenes remain underexplored.  In real driving scenarios, actions and explanations are inherently time-dependent: an AV may slow down because a traffic light changes, merge because an adjacent lane becomes clear, or stop because traffic ahead is no longer moving. Meanwhile, a deployed VLM should not only describe these events but also localize their temporal boundaries. This feature is vital for driving safety, situation awareness, as well as compliance with regulatory principles. For example, consider an AV traveling down a highway at over 50 mph in
the center lane. Another 

\begin{figure*}
  \centering
   \includegraphics[width=0.98\linewidth]{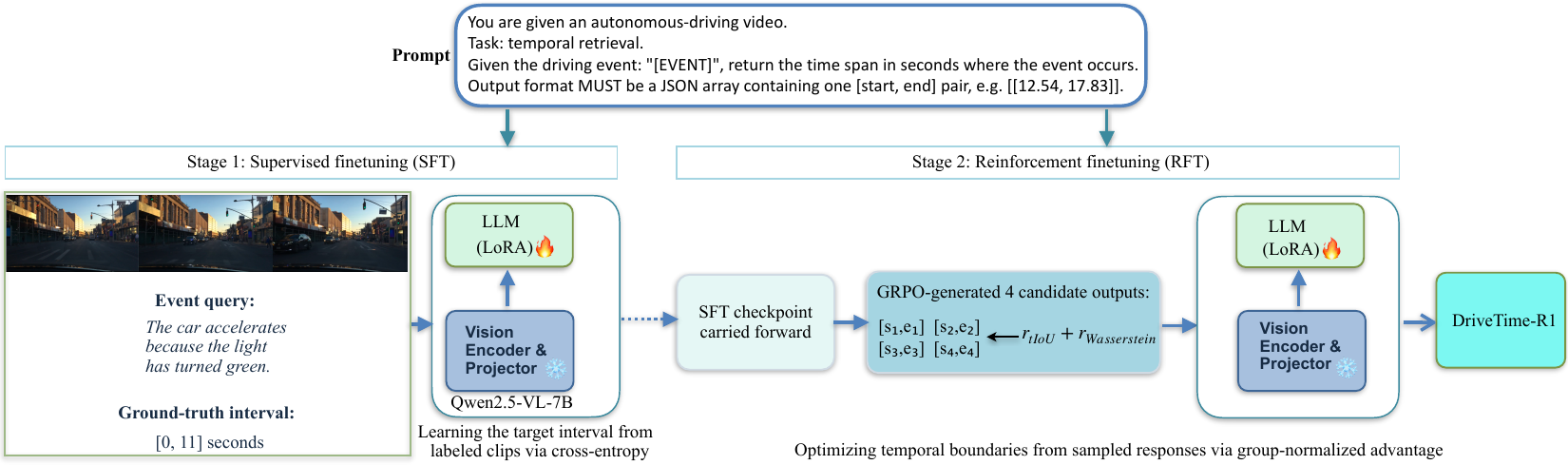}
   \caption {
   Overview of two-stage LoRA training of DriveTime-R1 with supervised fine-tuning (SFT) and reinforcement fine-tuning (RFT), with Qwen2.5-VL-7B as our base model. In SFT, annotated intervals provide target responses. In RFT, they are used to evaluate generated intervals with a reward combining temporal IoU and a dense boundary reward based on the Wasserstein distance.}
   \label{fig:drive_time_r1_training_fig}
\end{figure*} \hspace{-0.52cm}
vehicle in the left lane suddenly and aggressively cuts into the AV's lane without signaling, forcing the AV to apply emergency brakes. In this case, the start and end time of applying the emergency brake are significant for root cause analysis: Did the AV's joint perception and planning system react fast enough and long enough?  
Despite its importance, VLM-based temporal grounding thus far has received limited attention in autonomous driving.  To address this gap, we introduce \textit{DriveTime-R1},  an autonomous driving-focused temporal grounding VLM trained with reinforcement learning with verifiable rewards (RLVR) and backed by supervised finetuning (SFT) (see Figure \ref{fig:drive_time_r1_training_fig}).  Building on the pioneering work of Time-R1 \cite{wang2026time}, DriveTime-R1 incorporates a  \textit{dense boundary reward} that provides fine-grained feedback on predicted event start and end times, encouraging progressively more precise temporal localization during training. Through empirical investigations, we find that the temporal Wasserstein distance-based boundary reward \cite{zhu2026timelens2} yields strong model performance. We construct temporal grounding annotations from the BDD-X dataset \cite{kim2018textual}, which provides human-written action descriptions and explanations for driving videos with temporal annotations. Furthermore, we release \textit{BDD-TG}, a BDD-X-derived temporal grounding benchmark for autonomous driving scenarios, and evaluate DriveTime-R1 on it. The empirical results show that DriveTime-R1 performs well on BDD-TG and surpasses state-of-the-art temporal grounding, mainstream, and autonomous driving-focused VLMs by a significant margin (see Figure \ref{fig:radar_chart_mious}). Thus, DriveTime-R1 opens new avenues for improving the event localization ability of autonomous driving-based frontier models in dynamic traffic scenarios and is, to our knowledge, the first video temporal grounding model for autonomous driving. 
\\Overall, the main contributions of our paper are as follows:
\begin{itemize}
    \item We introduce DriveTime-R1, the first autonomous driving-focused temporal grounding VLM with strong capabilities in dynamic traffic scenarios;
    \item We show that combining temporal IoU with a Wasserstein distance-based dense boundary reward~\cite{zhu2026timelens2} within GRPO training leads to strong performance for driving-event grounding;
    \item We release BDD-TG, a BDD-X-derived video temporal grounding benchmark to advance research on the event localization ability of VLMs in autonomous driving.
\end{itemize}

\section{Related Work}
\label{sec:related_work}
\subsection{VLMs in Autonomous Driving}
VLMs have recently been integrated into the core architecture of autonomous driving systems for a variety of tasks \cite{zhou2024, cui2024survey, zhang2024vision, pmlr-v270-tian25c, zheng2026driveagent, li2026drive}. These models fall into two categories: models specialized for environmental perception and explainability, and models for planning and issuing control commands for an AV \cite{hu2025vision, li2026drive}. The studies in the first category typically use VLMs to analyze and understand traffic scenes and provide temporally evolving explanations using chain-of-thought (CoT) or question-answering (QA) mechanisms to enhance situation awareness and build trust in autonomous driving \cite{atakishiyev2024incorporating, marcu2024lingoqa, atakishiyev2024explainable, sima2024drivelm, ma2024dolphins, atakishiyev2025safety}. In contrast, the latter category generates driving trajectories or action commands for a vehicle, where a VLM serves as the core architecture of a vision-language-action (VLA) system \cite{hu2023planning, shao2024lmdrive, xu2024drivegpt4, xu2025drivegpt4, pmlr-v270-tian25c, hwang2025emma, zhou2026autovla}. Our study primarily focuses on the first category to enhance the temporal grounding ability of autonomous driving-specific VLMs through RL-based finetuning with effective reward shaping.   

\subsection{Temporal Grounding in VLMs}
Video temporal grounding, also known as moment retrieval via natural language, is the task of semantically localizing a specific temporal segment within an untrimmed video that corresponds to a natural language query \cite{gao2017tall, lin2023univtg, wu2025number, li2025llava, wang2026time, wu2025survey}. 

\begin{figure*}
  \centering
   \includegraphics[width=0.98\linewidth]{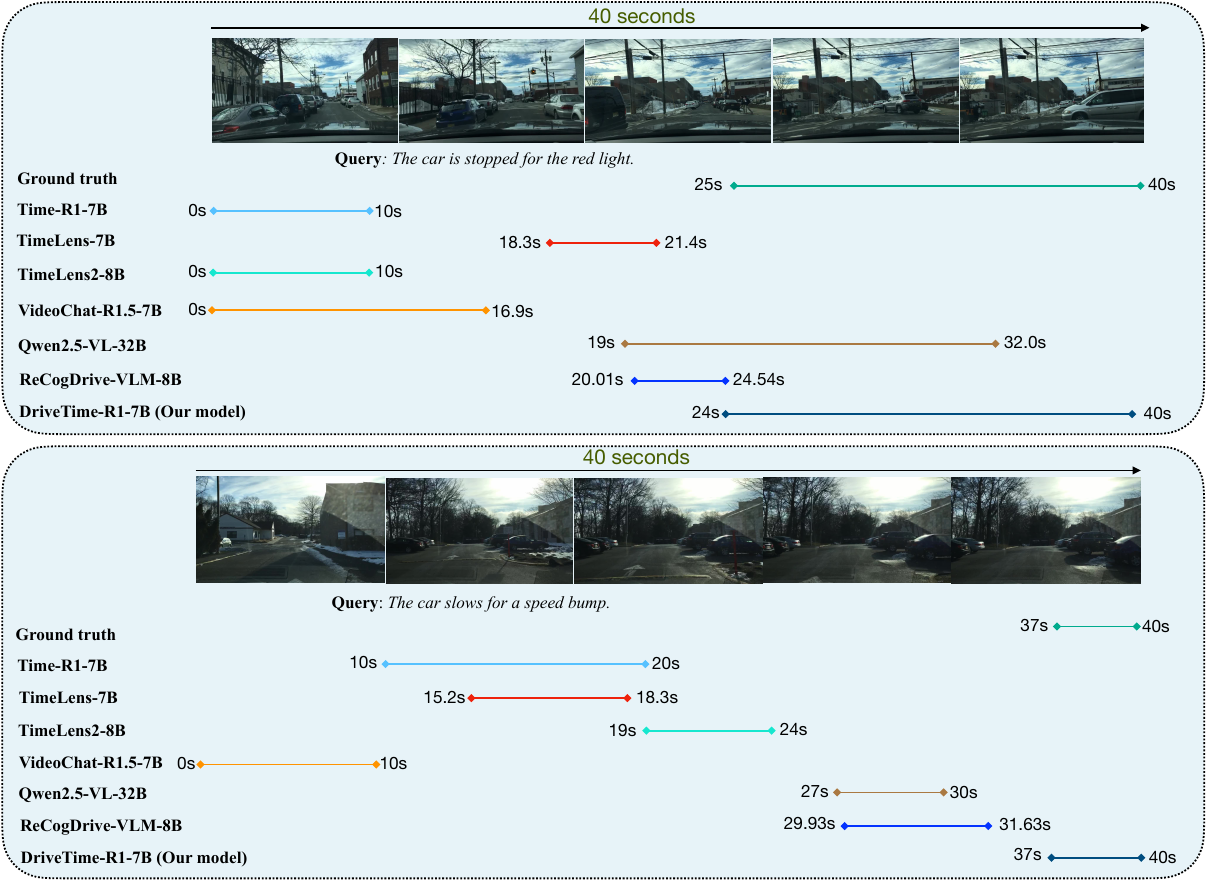}
   \caption {Qualitative examples of predicting temporal event boundaries in two autonomous driving scenes. DriveTime-R1 predicts the interval accurately, while other temporal-grounding, autonomous-driving-specific, and even larger-scale mainstream Qwen2.5-VL-32B cannot locate these temporal boundaries correctly. }
   \label{fig:temp_grounding_models_example}
\end{figure*} \hspace{-0.52cm}
In our task, given an autonomous driving scene (i.e., a video) represented as a sequence of clip features 

\begin{equation}
\mathcal{V} = \{\bm{v}_i\}_{i=1}^{T}, \quad \bm{v}_i \in \mathbb{R}^{d_v},
\end{equation}
and a description of such a scene (question), represented as a query embedding
\begin{equation}
\mathcal{Q} = \{\bm{q}_j\}_{j=1}^{L}, \quad \bm{q}_j \in \mathbb{R}^{d_q},
\end{equation}
the goal of video temporal grounding is to learn a mapping
\begin{equation}
f: (\mathcal{V}, \mathcal{Q}) \rightarrow (\hat{t}_{start}, \hat{t}_{end})
\end{equation}
where a target model predicts the start and end timestamps of actions or scenes within the video. Recent studies have explored temporal aspects of driving actions, scenes, and reasoning to some extent. Chang et al. \cite{chang2026probing} reveal that VLMs in general struggle with response consistency and temporal reasoning in autonomous driving, often relying on memorized patterns rather than true understanding. VLM-AutoDrive \cite{bhat2026vlm} has proposed a modular post-training framework that adapts VLMs for high-fidelity anomaly detection. Star-VLM \cite{kung2026star} introduces a framework that uses automotive radar data as scalable, cost-effective supervision to enhance VLMs' spatiotemporal reasoning ability. TrackTeller \cite{yu2025trackteller} tracks objects in dynamic 3D driving scenes by using multi-frame observations, motion history, and short-term interactions to resolve natural language descriptions that depend on object behavior. However, none of these studies have explicitly examined traffic scenes and AV actions with fine-grained temporal granularity. We address this gap by proposing a reinforcement finetuning (RFT) method that endows mainstream VLMs with temporal grounding.

\subsection{RL in LLMs and VLMs}
RL as an approach to AI has been successfully applied to a variety of domains and tasks, such as autonomous driving \cite{kiran2021deep}, robotics \cite{singh2022reinforcement, tang2025deep}, healthcare \cite{coronato2020reinforcement}, strategic games \cite{barros2025deep}, communications networks \cite{luong2019applications}, and, more recently, (M)LLM-driven language \cite{pternea2024rl} and vision tasks \cite{zhan2026vision}. In particular, RL from human feedback (RLHF) \cite{christiano2017deep} and RL with verifiable rewards (RLVR) \cite{lambert2025tulu} have been topics of interest for post-training LLMs and VLMs. In RLHF, a model is trained to align with human preferences by using human evaluations as a reward signal to optimize its behavior through RL. RLVR, by contrast, uses an automatic checker to provide an objective reward signal during training rather than relying on a learned human preference model. Recent studies have explored RLVR for video understanding~\cite{qin2026easyvideor1} and video generation~\cite{zhu2026video}. However, in critical applications such as autonomous driving, the impact of this paradigm on fine-grained event localization in dynamic traffic scenarios has not been studied substantially. In this work, we make the first attempt to address this gap.   
\section{Method}
\label{sec:method}
\subsection{GRPO: RL training for LLMs}
GRPO was introduced by DeepSeekMath \cite{shao2024deepseekmath} as a memory-efficient alternative to Proximal Policy Optimization (PPO) \cite{schulman2017proximal} by eliminating the separate critic/value function model, which substantially reduces memory and hardware costs during LLM training. DeepSeek-R1 \cite{guo2025deepseek} further adopted GRPO to train the
target LLM to reason step-by-step before the model gives a response. Given an input query $q$, a target LLM samples $C$ candidate outputs $o=\{o_1, \dots,o_C\}$, and a reward function $r(\cdot)$ assigns a scalar reward to each individual output, producing $\{r(o_1), \dots, r(o_C)\}$.
Within this setting, GRPO directs the target LLM to generate responses that maximize a weighted sum reward $R(o)$:
\begin{equation}
\label{eq:ro}
    R(o)=\sum_{i=1}^C\frac{\pi_\theta (o_i)}{\pi_{\theta_{\mathrm{old}}}(o_i)} \cdot
    \frac{r(o_i)-\mathrm{mean}(\{r(o_i)\}_{i=1}^C)}{\mathrm{std}(\{r(o_i)\}_{i=1}^C)}
\end{equation}
Here, $\pi_\theta(o)$ denotes the probability that the LLM generates response $o$, and $\pi_{\theta_{\mathrm{old}}}$ denotes the LLM parameters from the previous state. To maintain the stability of training, KL-divergence  is incorporated into the final objective of training as a regularizer to ensure similarity between $\pi_\theta$ and  $\pi_\mathrm{ref}$:

\begin{equation}
\label{eq:grpo_objective}
    \max_{\pi_\theta} \mathbb{E}_{o\sim \pi_{\theta_{\mathrm{old}}}(q)} [
        R(o) - 
        \beta \mathrm{D}_\mathrm{KL}(\pi_\theta \| \pi_\mathrm{ref})
    ] \\
\end{equation}
The coefficient $\beta$ controls the strength of the penalty on the divergence between $\pi_\theta$ and the reference model $\pi_\mathrm{ref}$, which is the SFT checkpoint in our setting.
\subsection{DriveTime-R1: RL-guided Temporal Grounding for Autonomous Driving Scenarios}
This subsection describes the reward design and training setup of our model.
\subsubsection{Reward shaping}
\textbf{Temporal IoU reward}. Formulating the task-specific reward function effectively plays a vital role in RLVR-guided model training for downstream vision tasks. Given the ground-truth event boundary $\mathcal{Y}$ = $[t_{start},t_{end}]$  and the model's prediction  $\hat{\mathcal{Y}}$ = $[t_{start}',t_{end}']$,   the core reward component of temporal grounding models is the temporal Intersection over Union (tIoU) between the predicted and ground-truth intervals, defined as follows:

\begin{equation}
    \mathrm{tIoU}(\hat{\mathcal{Y}}, \mathcal{Y})=\frac{|\mathcal{Y}\cap\hat{\mathcal{Y}}|}{|\mathcal{Y}\cup\hat{\mathcal{Y}}|}
\end{equation}
The RLVR-based temporal grounding model Time-R1~\cite{wang2026time} multiplies the tIoU by start- and end-boundary distance penalties to obtain $\tilde{r}_{\mathrm{tIoU}}(o)$, and adds a reasoning template-following reward $r_{\mathrm{format}}(o) \in \{0, 1\}$:

\begin{equation}
    r_{total}(o) = \tilde{r}_{\mathrm{tIoU}}(o) + r_{\mathrm{format}}(o)
\end{equation}
\textbf{Dense boundary reward}. While Time-R1's reward formulation might predict event boundaries correctly, it fails to gauge imperfect boundaries by their progress toward the ground truth, focusing mainly on overlap between prediction and ground truth. Meanwhile, this approach gives a near-miss and a wildly wrong prediction the same (zero) reward, providing no learning signal in GRPO. For instance, consider a driving event that happens with a ground-truth event boundary of [10-15] seconds. During training with GRPO, assume it generates two candidate responses with [4-9] and [36-40] intervals. For $\mathrm{tIoU}$, both the first and second predictions have zero overlap, so $\mathrm{tIoU} = 0$ for each of them. After group normalization in GRPO, both candidate responses receive the same advantage, so the model cannot distinguish which prediction is better based on their rewards. On the other hand, the first prediction is close to the ground truth, and the second one is far away. Thus, incorporating an effective \textit{dense boundary reward} mechanism into the final reward could rank the first prediction above the second one. This would give GRPO a meaningful gradient of ``move your prediction slightly to the right'' rather than ``you're equally wrong''. Inspired by this issue, we investigate a dense boundary reward formulation for temporal grounding and adopt a temporal Wasserstein reward \cite{zhu2026timelens2} along with $\mathrm{tIoU}$ to address this gap. Formally, we first compute one-dimensional Wasserstein distance to measure the cost of transport to move the predicted temporal interval onto the target ground truth:

\begin{equation}
\small
\begin{aligned}
W_1\!\left(U(\hat{\mathcal{Y}}),U(\mathcal{Y})\right)
&= \int_0^1 \Bigl|
(t_{\mathrm{start}}'-t_{\mathrm{start}}) \\
&\quad + u\bigl[
(t_{\mathrm{end}}'-t_{\mathrm{start}}')
-(t_{\mathrm{end}}-t_{\mathrm{start}})
\bigr]\Bigr|\,du .
\end{aligned}
\end{equation}

\begin{table}[!t]

\small
\centering

\caption{Temporal grounding performance of DriveTime-R1 compared to mainstream, temporal grounding-focused and autonomous driving-based VLMs on the BDD-TG benchmark.}
\label{tab:main_res_table}
\small
\setlength{\tabcolsep}{2.5pt}
\renewcommand{\arraystretch}{1.05}
\resizebox{\columnwidth}{!}{%
\begin{tabular}{lcccc}
\toprule
\textbf{Model} &\textbf{R1@0.3 $\uparrow$} & \textbf{R1@0.5 $\uparrow$} & \textbf{R1@0.7 $\uparrow$}  & \textbf{mIOU $\uparrow$}\\
\midrule
\multicolumn{5}{c}{\textit{{Mainstream VLMs}}} \\

\shortstack[l]{Qwen2.5-VL-7B \cite{qwen2025vl72b}} & 36.93 & 22.99 & 11.24 & 25.44 \\ (base model) \\
Qwen3-VL-8B \cite{bai2025qwen3}& 39.20& 24.85& 15.05& 28.86\\
Qwen2.5-VL-32B \cite{qwen2025vl72b} & 41.80& 26.89& 12.40& 28.45\\
InternVL3-8B \cite{zhu2025internvl3}  & 28.70& 17.60& 9.94& 20.91\\
InternVL3.5-8B \cite{wang2025internvl3} &  32.70& 21.50& 12.26& 23.66\\
InternVL3-14B \cite{zhu2025internvl3} & 33.21& 21.18& 12.12& 24.65\\
\midrule
\multicolumn{5}{c}{\textit{Autonomous driving VLMs}} \\

DriveMM-8B$_{\mathrm{ICCV\,2025}}$ \cite{huang2025robotron} & 0.60& 0.33& 0.09& 0.62\\
DriveLM-Reason-7B$_{\mathrm{[CVPRW \, 2025]}}$ \cite{chahe2025reasondrive} & 3.11& 1.44& 0.70& 2.16\\
ReCogDrive-8B$_{\mathrm{ [ICLR \, 2026]}}$ \cite {xiong2026recogdrive}& 24.11& 13.33& 6.83& 16.99\\
\midrule
\multicolumn{5}{c}{\textit{Temporal grounding VLMs}} \\

VTG-LLM-7B$_{\mathrm{AAAI\,2025}}$ \cite{guo2025vtg}& 11.62& 7.80& 4.41& 8.25\\
Time-R1-7B$_{\mathrm{NeurIPS\,2025}}$ \cite{wang2026time}& 37.67 & 22.02 & 10.59& 25.34\\
VideoChat-R1.5-7B$_{\mathrm{NeurIPS\,2025}}$ \cite{yan2026videochat}& 39.57& 22.25& 10.92& 26.49\\
TimeLens-7B$_{\mathrm{CVPR\,2026}}$ \cite{zhang2026timelens}& 39.06 & 24.80 & 14.96& 27.95\\
TimeLens2-8B$_{\mathrm{arXiv\,2026}}$ \cite{zhu2026timelens2}& 40.78 & 23.08 & 12.63& 30.57\\
{\textbf{DriveTime-R1-7B} (our model)} & \textbf{62.84} & \textbf{50.77} & \textbf{31.26} & \textbf{45.54} 
\\

\bottomrule
\end{tabular}
}
\end{table} \hspace{-0.55cm}
where $U(\cdot)$ denotes the uniform distribution over an interval and $u \in [0,1]$ indexes its quantiles. Within this notation, we formulate the total reward within GRPO training as follows:

\begin{equation}
\label{eq:main_reward}
\footnotesize
r(\hat{\mathcal{Y}},\mathcal{Y})=
\begin{cases}
\operatorname{tIoU}(\hat{\mathcal{Y}},\mathcal{Y})
+\exp\!\left(
-\dfrac{W_1(U(\hat{\mathcal{Y}}),U(\mathcal{Y}))}
{t_{\mathrm{end}}-t_{\mathrm{start}}}
\right),
& \text{valid},\\[4pt]
-1, & \text{invalid}.
\end{cases}
\end{equation}
We denote the two reward terms in Equation~\ref{eq:main_reward} as $r_{\mathrm{tIoU}}$ and $r_{\mathrm{Wasserstein}}$, respectively. A prediction is considered valid if it can be parsed as an interval $[t_{\mathrm{start}}', t_{\mathrm{end}}']$ with finite endpoints and $t_{\mathrm{start}}' < t_{\mathrm{end}}'$; otherwise, the reward is $-1$. During training with  GRPO, the target VLM  inputs the video frames ${k_1, \dots, k_t}$ and the natural language query $q$ as input and generates $C$ candidate outputs ${o_1, \dots, o_C}$, where each response is computed as $o_i = \mathcal{F}(k_1, \dots, k_t; q)$.  
Each response is scored using Equation~\ref{eq:main_reward}. The resulting scores are then used in Equation~\ref{eq:ro}, and the model is optimized using Equation~\ref{eq:grpo_objective}.

\subsubsection{Training Details}

One of the main challenges in training DriveTime-R1 to localize driving events with fine-grained temporal understanding is the lack of temporal grounding datasets for this purpose. Precise temporal boundaries for a driving event are paramount, as a recent study shows that training-data annotation quality plays an indispensable role in endowing a target VLM with rigorous temporal grounding capabilities \cite{zhang2026timelens}. Most driving datasets with event boundaries provide categorical labels \cite{ramanishka2018hdd, yao2023dota, singh2023road}. BDD-X~\cite{kim2018textual} instead pairs event boundaries with human-written descriptions of vehicle actions and their justifications, which our
\begin{figure}[t]
  \centering
   \includegraphics[width=\linewidth]{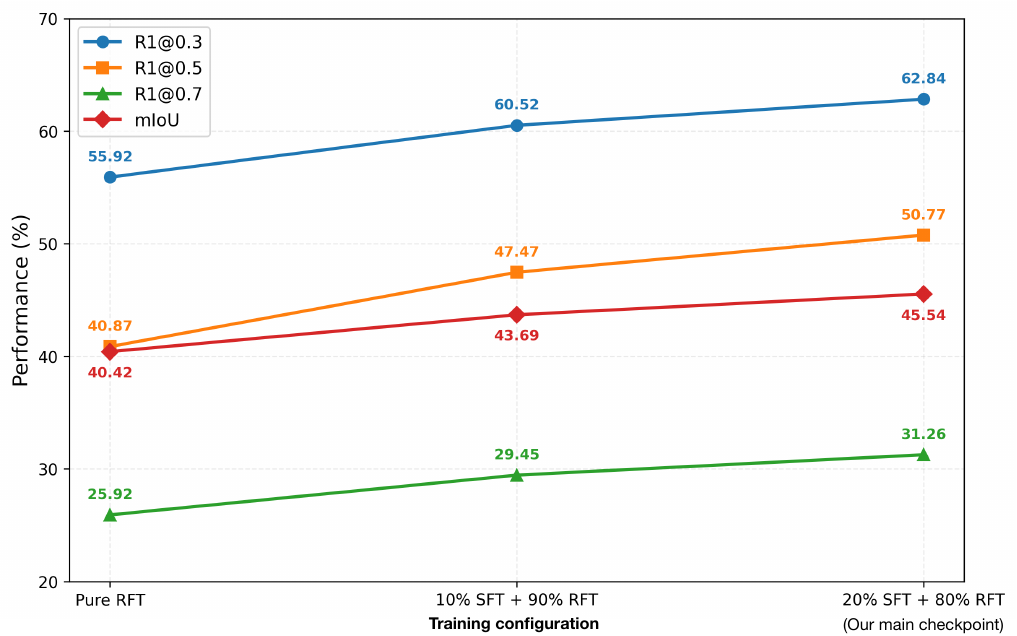}
   \caption {The impact of SFT cold start on the model's performance }
   \label{fig:rft_sft_ablation}
\end{figure}
explanation-conditioned queries require. We collect 18,188 video-query annotations from 4,641 videos from the BDD-X benchmark and use them for training the base model. The videos are 40 seconds long on average. For training, we unified scene descriptions with explanations, so each query provides relevant reasoning for the action taken by a vehicle or an event occurring around it, along with fine-grained temporal boundaries. We used 20\% of the data for SFT as a cold start. The SFT stage uses token-level cross-entropy loss on the target interval, formatted as [\textit{start}, \textit{end}], and the loss is applied to the assistant's response tokens. In the RFT stage, we sample $C = 4$  responses for each video–event prompt and score them using the temporal IoU and Wasserstein reward. We normalize rewards within each group to obtain response-level advantages, then optimize the generated tokens with a group-relative policy-gradient objective and a KL penalty against the reference model (\(\beta=0.04\)):

\begin{equation}
A_i =
\frac{r_i - \operatorname{mean}(r_1,\ldots,r_4)}
{\operatorname{std}(r_1,\ldots,r_4) + 10^{-4}},
\end{equation}
where $r_i = r(\hat{\mathcal{Y}}_i, \mathcal{Y})$ is the reward of the $i$-th response computed with Equation~\ref{eq:main_reward}. This encourages intervals with more accurate temporal boundaries while keeping the updated policy close to SFT initialization. The constant $10^{-4}$ prevents division by zero when all rewards in a group are equal. We provide more details on model training in the Supplementary Material.
\subsection{BDD-TG: Video Temporal Grounding Benchmark for Autonomous Driving}

In addition to the training data, we collect 2,153 video-query samples from BDD-X. Similarly, we unify driving event descriptions with causal explanations via \textit{because}, \textit{as}, \textit{for} conjunctions and map composed queries to their relevant temporal boundaries. We call this benchmark \textit{BDD-TG}, dedicated to video temporal grounding for driving scenarios, and will release it to further evaluate autonomous 

\begin{figure*}[t]
    \centering
    \includegraphics[width=\textwidth]{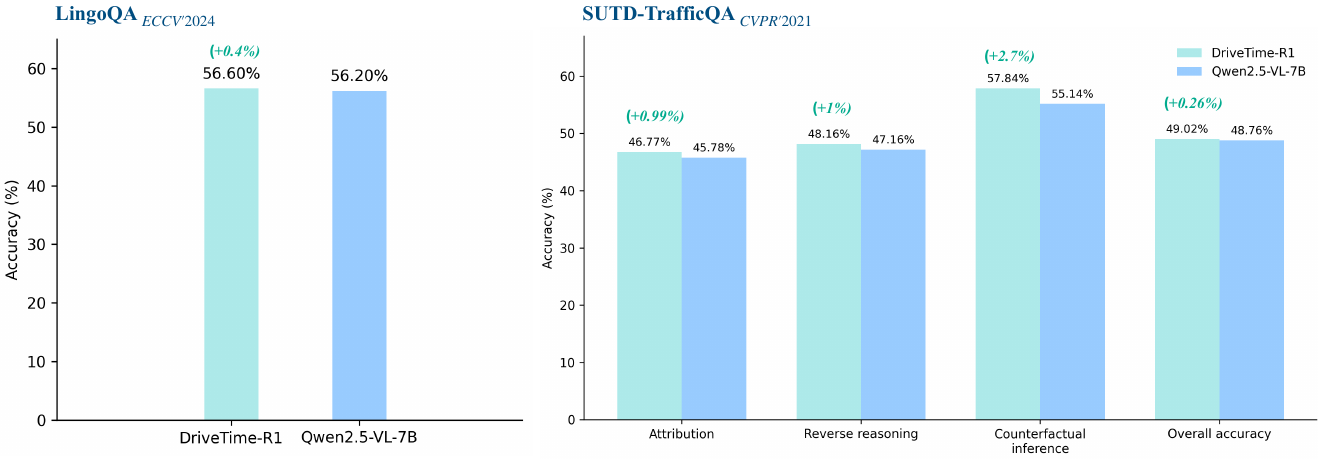}
    \caption{The performance of DriveTime-R1 on the LingoQA and SUTD-TrafficQA benchmarks compared to the baseline.}
    \label{fig:lingoqa_sutd_trafficqa_results}
\end{figure*} \hspace{-0.52cm}
driving VLMs on temporal grounding. We particularly emphasize combining driving event descriptions with causality, 
as autonomous driving VLMs often need explanation generation ability when evaluated on traffic scenarios. Consequently, BDD-TG focuses on temporal grounding with queries that describe both a driving action and its cause.      

\section{Experiments}
\label{sec:experiments}
We evaluate our model against general-purpose, autonomous-driving-focused, and temporal-grounding VLMs. We also assess DriveTime-R1's generalization on two autonomous driving-specific VideoQA benchmarks. \\
\noindent\textbf{Implementation details.} 
We adopt Qwen2.5-VL-7B-Instruct as our base model. Each video in the training dataset is sampled at 2 FPS. We train DriveTime-R1 in two stages. First, we perform one epoch of SFT on 20\% of the 18,188 training annotations. In the second stage, we perform five epochs of RFT on the remaining 80\% of samples. Both stages use LoRA \cite{hu2022lora} training  with rank \(r=32\), scaling factor \(\alpha=64\), and dropout \(0.05\) with a per-device batch size of 1. The learning rate is \(2\times10^{-5}\) for SFT and \(1\times10^{-6}\) for RFT. We trained our model on four NVIDIA L40S GPUs, each with 48 GB of memory.\\
\noindent\textbf{Evaluation.} We report the standard Recall@1 (R1) metric for temporal grounding experiments, which measures the percentage of samples whose highest-ranked predicted segment has an IoU of at least \(a\), where \(a \in \{0.3, 0.5, 0.7\}\). We also evaluate the mIoU score, which measures the average IoU on all test samples. For autonomous driving-focused VideoQA benchmarks, we report accuracy as a primary metric, following the official evaluation guidelines. 
\subsection{Main Results}
\noindent\textbf{DriveTime-R1 outperforms mainstream and temporal-grounding-focused VLMs with a large margin.} Across experiments on the BDD-TG benchmark, DriveTime-R1 surpasses all the compared temporal grounding and general-purpose VLMs with a substantial margin, as seen in Table \ref{tab:main_res_table}. Our model improves the performance of the base model, Qwen2.5-VL-7B, by 20.02 and 20.10 percentage points (pp) on the most challenging metrics, R1@0.7 and mIOU, respectively. Moreover, our 7B model also outperforms the larger InternVL and QwenVL models with a huge gap.  DriveTime-R1 beats Qwen2.5-VL-32B by 21.04, 23.88, 18.86, and 17.09~pp on R1@0.3, R1@0.5, R1@0.7, and mIOU metrics, while the relative margins are even larger when
our model is compared to InternVL3-14B. Furthermore, when evaluated against temporal-grounding VLMs, DriveTime-R1 again achieves the best performance on all metrics. The employed temporal grounding models achieve just below 15\% and 31\% on R1@0.7 and mIOU on BDD-TG, respectively, while DriveTime-R1 achieves 31.26\% and 45.54\% on these metrics (see Figure \ref{fig:temp_grounding_models_example} for qualitative examples).\\
\noindent\textbf{Advanced autonomous driving-optimized VLMs fail in temporally localizing driving events.} Our experiments on three autonomous driving-focused VLMs reveal surprising findings. While all of these models show superior results in perception, prediction, planning, and reasoning tasks, they fail to ground events with their temporal boundaries. For instance, DriveMM-8B \cite{huang2025robotron} and reasoning-tuned DriveLM-7B from ReasonDrive \cite{chahe2025reasondrive} perform very poorly on BDD-TG and fail to follow the instruction of predicting temporal boundaries in the great majority of evaluation samples. ReCogDrive-8B performs considerably better than those VLMs and achieves R1@0.3 and mIOU scores of 24.11\% and 16.99\%, respectively; however, its performance remains substantially below that of DriveTime-R1. These observations disclose two important nuances. First, most of existing autonomous driving-grounded VLMs have not

\begin{figure*}[t]
    \centering
    \includegraphics[width=\textwidth]{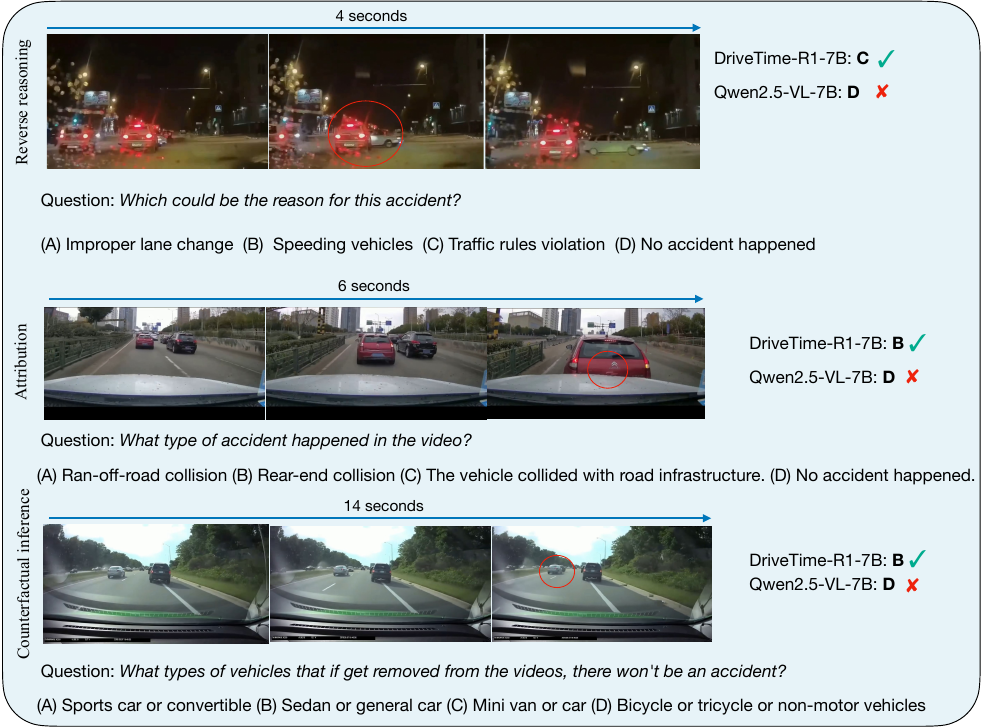}
    \caption{ Qualitative examples of DriveTime-R1-7B compared to Qwen2.5-VL-7B on samples from SUTD-TrafficQA with reasoning-based QA. We have overlaid the red circles to highlight the main moment/scene related to the question. }
    \label{fig:sutd_traffic_qa_qual_examples}
\end{figure*} \hspace{-0.55cm} 
addressed the time granularity of event localization, even though this aspect is integral to regulatory principles, as shown in the example in the Introduction section.  Furthermore, because temporal grounding remains largely unsolved, BDD-TG, as a new benchmark, could stress-test next-generation driving-specific VLMs on temporal grounding and reveal their strengths and limitations. 

\subsection{Performance on Autonomous Driving-Specific Video Question Answering Benchmarks}
We assess DriveTime-R1 on two relevant VideoQA benchmarks, LingoQA \cite{marcu2024lingoqa} and SUTD-TrafficQA \cite{xu2021sutd}, to test its generalization to driving scenes and compare it with the baseline. LingoQA tests frontier VLMs' ability to explain temporally evolving driving scenes. We use its official evaluation dataset, which consists of 500 questions with multiple reference answers. The SUTD-TrafficQA benchmark also focuses on video-based causal inference and event 
\begin{table}[!t]

\small
\centering

\caption{Ablation study on the impact of the number of RLVR training epochs on the model's performance on BDD-TG.}
\label{tab:multi_single_epochs_RLVR}
\small
\setlength{\tabcolsep}{2.5pt}
\renewcommand{\arraystretch}{1.05}
\resizebox{\columnwidth}{!}{%
\begin{tabular}{lcccc}
\toprule
\textbf{RLVR setting} &\textbf{R1@0.3} & \textbf{R1@0.5} & \textbf{R1@0.7}  & \textbf{mIOU}\\
\midrule
1-epoch training & 48.40 & 33.26 & 18.16 & 33.76 \\
3-epoch training & 51.97& 37.02& 21.83& 36.96\\
5-epoch training & \textbf{55.92}& \textbf{40.87}& \textbf{25.92}& \textbf{40.42}\\
\bottomrule
\end{tabular}
}
\end{table}
understanding in complex, real-world traffic situations with several question categories. The benchmark includes 6,075 multiple-choice questions from 4,111 videos for evaluating VLMs on various aspects of traffic scenarios. We specifically assess our model on reasoning- and explainability-related question categories of SUTD-TrafficQA. Figure \ref{fig:lingoqa_sutd_trafficqa_results} shows the performance of DriveTime-R1 against the baseline on both benchmarks. As seen, DriveTime-R1 
\begin{table}[!t]

\small
\centering

\caption{Ablation study on various reward formulations for DriveTime-R1 evaluated on BDD-TG with 5-epoch training}
\label{tab:reward_design_table}
\small
\setlength{\tabcolsep}{2.5pt}
\renewcommand{\arraystretch}{1.05}
\resizebox{\columnwidth}{!}{%
\begin{tabular}{lccc}
\toprule
\textbf{Reward design} &\textbf{R1@0.3}  & \textbf{R1@0.5}  & \textbf{R1@0.7}\\
\midrule
$r_{\mathrm{tIoU}} + r_{\mathrm{Wasserstein}}$ (ours) & \textbf{55.92} & {40.87}&\textbf{25.92}  \\
$r_{\mathrm{tIoU}} + r_{\mathrm{Wasserstein}} + r_{\mathrm{format}}$& 55.46& 40.59& {24.90}\\
$r_{\mathrm{tIoU}}$& 55.64& \textbf{41.15}&{25.55}\\
\bottomrule
\end{tabular}
}
\end{table} 
maintains its robust performance in challenging, scene-grounded VideoQA tasks while already excelling at its core task, temporal grounding. While our model shows only a marginal improvement over the baseline (0.4~pp) on LingoQA, it shows a 2.7~pp improvement in the counterfactual inference category, with small increases in attribution, reverse reasoning, and overall accuracy metrics (see Figure~\ref{fig:sutd_traffic_qa_qual_examples}). Thus, the results suggest that temporal grounding training with explanation-augmented queries can improve temporal localization while preserving general scene understanding.

\subsection{Ablation Study}
\subsubsection{Impact of the Number of Epochs in RL Training}
We analyze the impact of multi-epoch training versus single-epoch training in a pure RFT setting. As shown in Table \ref{tab:multi_single_epochs_RLVR}, increasing the number of epochs from 1 to 5 improves the models' performance.  All metrics improve by at least 3~pp compared with the 3-to-1 and 5-to-3 epoch comparisons. In the 1-epoch setting, R1@0.7 and mIOU are 18.16\% and 33.76\%, while the 5-epoch setting raises them to 25.92\% and 40.42\%, respectively. These observations confirm the benefit of multi-epoch training for RLVR.

\subsubsection{Impact of Reward Shaping}
\begin{figure}[t]
  \centering
   \includegraphics[width=\linewidth]{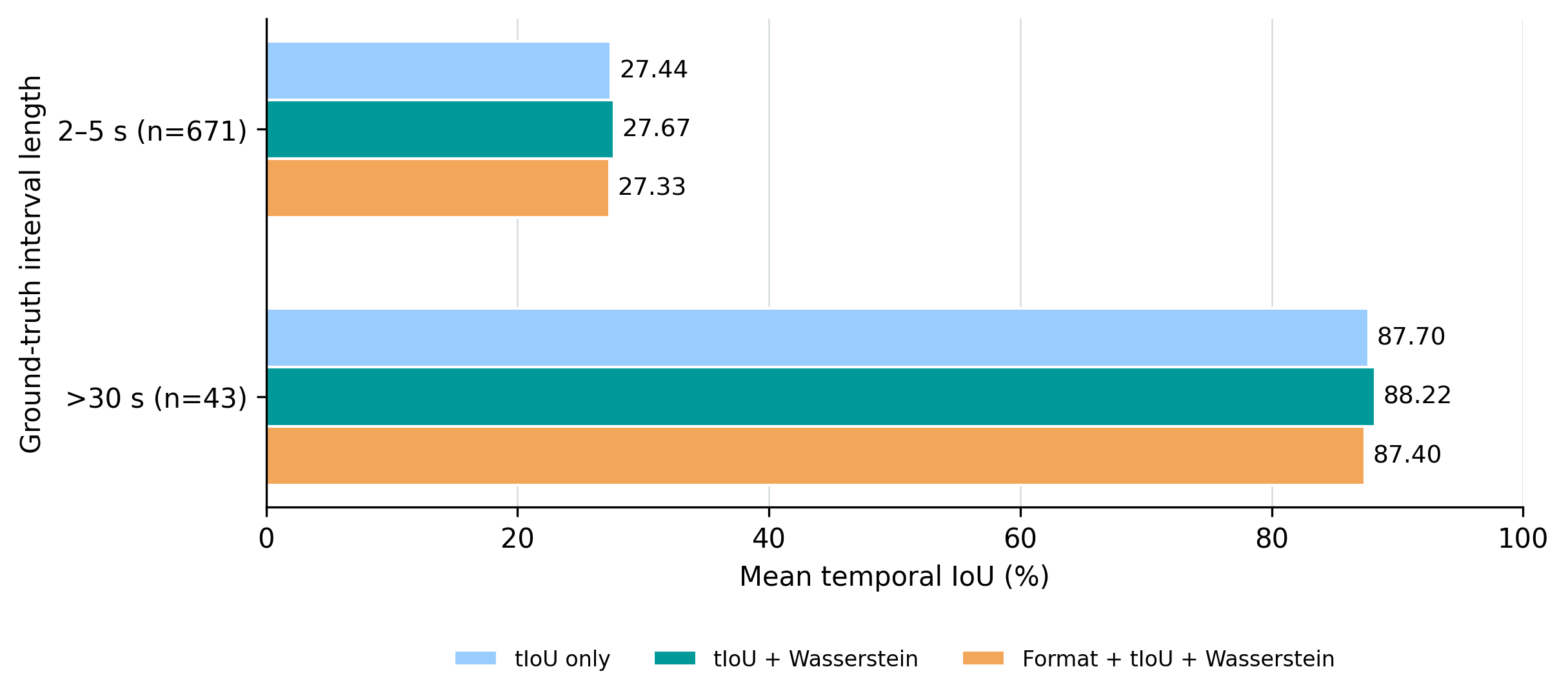}
   \caption {mIoU of different reward designs on BDD-TG samples with short (2--5 s) and long (over 30 s) ground-truth intervals.}
   \label{fig:interval_mious}
\end{figure}

 We compare our main reward function to its alternatives, comprising ($r_{\mathrm{tIoU}} + r_{\mathrm{Wasserstein}} + r_{\mathrm{format}}$) and  ($r_{\mathrm{tIoU}}$) settings in Table \ref{tab:reward_design_table}. Our main reward function beats them with a small margin in R1@0.3 and R1@0.7, while $r_{\mathrm{tIoU}}$  reward setting is slightly better at R1@0.5. We further quantitatively evaluate these reward functions on short intervals (2--5 seconds) and long intervals (over 30 seconds) (Figure~\ref{fig:interval_mious}). Our reward design consistently outperforms both alternatives across both interval ranges, suggesting that combining $r_{\mathrm{tIoU}}$ and $r_{\mathrm{Wasserstein}}$ can improve temporal grounding performance. The results also suggest that adding a format reward does not improve evaluation metrics, while Wasserstein supervision can benefit localization at the stricter 0.7 threshold. We provide more details on reward design for temporal grounding in the Supplementary Material. 

\subsubsection{Impact of SFT Cold Start}
We analyze how the SFT cold start affects our model's performance. In this regard, we compare pure RFT-based fine-tuning (5 epochs) on the entire training dataset against two

 \hspace{-0.5cm}
SFT-initialized RFT configurations: (1) SFT on 10\% of the training data (1 epoch), followed by RFT on the remaining 90\% (5 epochs), and (2) SFT on 20\% of the training data (1 epoch), followed by RFT on the remaining 80\% (5 epochs), where the last one is the training setting for our main checkpoint. As seen in Figure~\ref{fig:rft_sft_ablation}, the SFT cold start boosts our model's performance significantly in all metrics. For instance, the model based on the SFT with 10\% of the training data shows a 3.53 and 3.27~pp increase in R1@0.7 and mIOU scores on BDD-TG compared to the pure RFT-based model. When the SFT training data is set to 20\%, the same performance improvement trend holds, and the mIOU score reaches 45.54\%. Hence, as also corroborated by recent studies \cite{zhang2026timelens, zhu2026timelens2}, revealing the best training recipe and data distribution is vital for understanding the key contributors to the model's performance in temporal grounding.
\subsection{Discussion and Limitations}
Our study aims to address a gap in state-of-the-art autonomous driving by underscoring the temporal grounding ability of autonomous driving-specific VLMs.  DriveTime-R1, to our knowledge the first attempt at this problem, confirms that training VLMs with a rigorous training recipe can endow them with strong temporal grounding and scene-understanding capabilities. However, our model also has several limitations. Our training and evaluation videos are short, 40 seconds long on average. Moreover, we have not evaluated our model in scenes with adverse weather conditions. We plan to explore these as future directions.  

\section{Conclusion}
In this paper, we presented DriveTime-R1, an autonomous-driving VLM with enhanced temporal grounding in driving scenes, built with RFT training and supported by SFT cold start. We also release BDD-TG, a video temporal grounding benchmark to accelerate research on the temporal localization ability of VLMs in autonomous driving scenarios. We hope our work will motivate future research toward building powerful autonomous driving-specific VLMs with robust scene understanding and temporal grounding abilities.

\section*{LLM Usage Statement}
Each sentence of this paper has been written by us, the authors. We used Codex (OpenAI) 1) to help with coding for model training and evaluation, and 2) to make minor edits to authors-written sentences in the Main Results section. We manually verified each code module Codex produced for our target tasks. We drew the figures in Keynote, and no LLM was used to generate them. 

\section*{Acknowledgement}
\label{sec:acknow}

This research was supported by the Alberta Machine Intelligence Institute (Amii), the Natural Sciences and Engineering Research Council of Canada (NSERC) (including DGECR-2022-00369 and RGPIN-2022-03469), the NSERC CREATE program (fD2D), and Alberta Innovates. We are also grateful to the Digital Research Alliance of Canada for providing GPUs to run our experiments.

{
    \small
    \bibliographystyle{ieeenat_fullname}
    \bibliography{main}
}

\clearpage
\setcounter{page}{1}
\maketitlesupplementary

\section{Details of the Compared Models}
This section presents details of the VLMs compared on the BDD-TG benchmark. 
\subsection{Mainstream VLMs}
As shown in Table \ref{tab:main_res_table}, our compared mainstream VLMs include 7B and 32B models from Qwen2.5-VL \cite{qwen2025vl72b}, an 8B model from Qwen3-VL \cite{bai2025qwen3}, 8B and 14B models from InternVL3 \cite{zhu2025internvl3}, and an 8B model from the InternVL3.5 series \cite{wang2025internvl3}. Qwen2.5-VL uses a native dynamic-resolution Vision Transformer (ViT) with window attention to efficiently handle varying-size images and videos lasting several hours. Qwen3-VL further augments it by integrating DeepStack, which injects multi-level ViT features into the language model for better vision-language alignment, and interleaved MRoPE for strong spatio-temporal alignment for videos. InternVL3 incorporates Variable Visual Position Encoding for extended contexts and is post-trained with SFT, followed by Mixed Preference Optimization. Finally, its current latest version, InternVL3.5, builds on its predecessor with Cascade Reinforcement Learning for advanced reasoning skills and introduces a Visual Resolution Router for dynamic compression of visual tokens. 

\subsection{Autonomous Driving VLMs}
\textbf{DriveMM} \cite{huang2025robotron} is an autonomous driving-focused ``all-in-one'' VLM for handling a variety of tasks such as perception, prediction, and planning. The model primarily addresses the insufficient generalization observed in other autonomous driving VLMs. 
We have used the DriveMM-8B model checkpoint at
\url{https://huggingface.co/DriveMM/DriveMM} for evaluation on the BDD-TG benchmark.\\
\textbf{DriveLM-Reason} \cite{chahe2025reasondrive} explores reasoning-enhanced training to improve VLM accuracy across diverse autonomous driving tasks. The study explores 3B to 11B models from QwenVL, LLaMA, and LLaVA series and shows that reasoning-based model training substantially improves performance compared to pure answer-based training across the tested models. We have used the model checkpoint at \url{https://huggingface.co/ac4462/Qwen2.5-VL-7B-DriveLM-Cot} for evaluation on BDD-TG. \\
\textbf{ReCogDrive} \cite{xiong2026recogdrive} is an end-to-end autonomous driving framework that unifies VLMs with a diffusion-based trajectory planner and RL to advance sequential, human-like cognitive reasoning and driving priors with VLMs. At its core, the framework resolves the language-action mismatch by injecting the VLM's learned driving priors directly into a diffusion planner, enabling smooth and continuous vehicle control. We have used the model checkpoint at \url{https://huggingface.co/owl10/ReCogDrive-VLM-8B} for evaluation on BDD-TG.

\subsection{Temporal Grounding VLMs}
\textbf{VTG-LLM} \cite{guo2025vtg} injects timestamp knowledge into VLMs to improve the temporal grounding ability of mainstream VLMs.  The model incorporates special absolute-time tokens into the model's vocabulary to pinpoint events and prevent temporal concept shifts, and leverages a slot-based compression technique when sampling multi-frame video inputs to reduce redundancy. We have used the model checkpoint at \url{https://huggingface.co/Yongxin-Guo/VTG-LLM} for evaluation on BDD-TG.\\
\textbf{Time-R1} \cite{wang2026time} is a reasoning-guided post-training framework that generates a CoT description and then predicts precise video timestamps, optimized via GRPO-based training. The model uses a timestamp-aware tIoU reward and a structured-format reward during GRPO training to endow a pretrained VLM with strong temporal grounding. We have used the model checkpoint at \url{https://huggingface.co/Boshenxx/Time-R1-7B} for evaluation on BDD-TG. \\
\textbf{VideoChat-R1.5} \cite{yan2026videochat} proposes a Visual Test-Time Scaling approach that allows the VLM to spend more computational power on perception during inference to increase target accuracy step-by-step. Inspired by human-like attention, the model mimics how humans watch videos by progressively narrowing its focus to specific regions of interest and uses RL with spatio-temporal supervision for reasoning optimization. We have used the model checkpoint at \url{https://huggingface.co/OpenGVLab/VideoChat-R1_5-7B} for evaluation on BDD-TG.  \\
\textbf{TimeLens} \cite{zhang2026timelens} is
a general-purpose temporal-grounding VLM trained with GRPO built upon Qwen2.5-VL-7B, combining an improved timestamp-encoding strategy with the high-quality TimeLens-100K temporal grounding dataset. The model trained with this recipe and data significantly outperforms the base model and even proprietary models such as GPT-5 and Gemini-2.5-Flash. We have used the model checkpoint at \url{https://huggingface.co/TencentARC/TimeLens-7B} for evaluation on BDD-TG.\\
\textbf{TimeLens2} \cite{zhu2026timelens2} is an improved version of TimeLens that introduces a one-dimensional Wasserstein distance as a

\begin{figure*}[t]
    \centering
    \includegraphics[width=\textwidth]{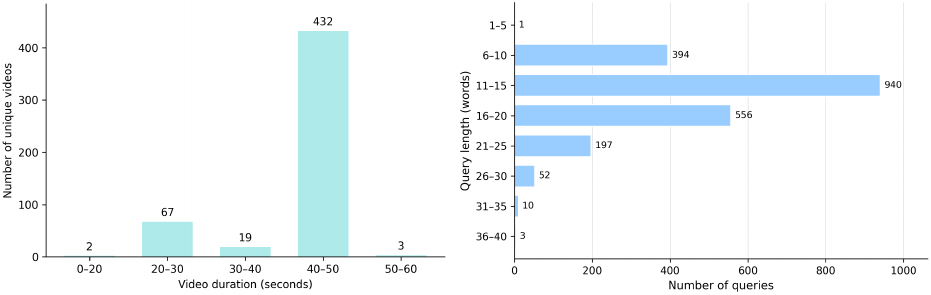}
    \caption{The statistical overview of the BDD-TG benchmark with respect to video durations and query lengths}
    \label{fig:bdd-tg-stats}
\end{figure*} \hspace{-0.55cm}
boundary proximity checker within RLVR training. The model treats video temporal evidence as a variable-cardinality interval set throughout both supervision and RL-based optimization. In our paper, we adapt TimeLens2's Wasserstein distance approach to our reward function to ground autonomous driving scenes temporally during RLVR training. We have used the model checkpoint at \url{https://huggingface.co/MCG-NJU/TimeLens2-8B} for evaluation on BDD-TG.\\ 

\section{More Details on Training of DriveTime-R1}
\label{sec:training_details}
The main checkpoint of DriveTime-R1 was obtained through one epoch of SFT on 20\% and five epochs of RFT on the remaining 80\% of 18,188 video-query samples from the BDD-X benchmark. Finetuned on four NVIDIA L40S GPUs, each with 48 GB of memory, the SFT stage took about 1.81 hours, and RFT took 93 hours, for a total training time of about 95 hours.  \\
During the RFT stage, we initially set the number of candidate generations within GRPO to $C = 8$. However, it produced an out-of-memory (OOM) error on the specified compute resources. Consequently, we set that number to $C = 4$ for training our model. Given the nature of the task, GRPO training could benefit from more candidate rollouts on more powerful machines, which we plan to explore as a continuation of our preliminary work.

\section{Reward Design for Temporal Grounding}
This section gives further details on the reward in Equation~\ref{eq:main_reward}. Let $\Delta_s = t_{\mathrm{start}}' - t_{\mathrm{start}}$ and $\Delta_e = t_{\mathrm{end}}' - t_{\mathrm{end}}$ denote the start- and end-boundary errors. Since the quantile function of $U(\hat{\mathcal{Y}})$ at $u$ minus that of $U(\mathcal{Y})$ equals $(1-u)\Delta_s + u\Delta_e$, the one-dimensional Wasserstein distance has a closed form:
\begin{equation}
W_1 = 
\begin{cases}
 \dfrac{|\Delta_s + \Delta_e|}{2}, & \Delta_s \Delta_e \geq 0,\\[4pt]
\dfrac{\Delta_s^2 + \Delta_e^2}{2(|\Delta_s| + |\Delta_e|)}, & \Delta_s \Delta_e < 0.
\end{cases}
\end{equation}
When both boundaries are shifted in the same direction, $W_1$ equals the distance between the centers of the two intervals. As a result, $r_{\mathrm{Wasserstein}} \in (0, 1]$ equals 1 only for an exact match and decreases smoothly as the prediction moves away from the ground truth, even when the two intervals do not overlap.
Normalizing $W_1$ by the ground-truth duration makes the reward comparable across short and long events. For a valid prediction, the total reward lies in $(0, 2]$, whereas an invalid prediction receives $-1$.

We revisit the example in Section~3.2.1, where the ground-truth event is $[10, 15]$  seconds and two candidates are $[4, 9]$ and $[36, 40]$ seconds. Both candidates have $\mathrm{tIoU} = 0$. However, $W_1 = 6$ for the first candidate and $W_1 = 25.5$ for the second, which yields $r_{\mathrm{Wasserstein}} = e^{-1.2} \approx 0.301$ and $e^{-5.1} \approx 0.006$, respectively. The near-miss prediction thus receives a higher reward and group-normalized advantage than the distant one, yielding a relative learning signal that is unavailable with tIoU alone. The ablation results of this reward design are reported in Table~3 and Figure~7 of the main paper.

\section{BDD-TG Benchmark}
The BDD-TG benchmark contains 2,153 driving event queries across 523 videos from BDD-X. For each sample pair, we unify the driving event description with causality, so each query follows the structure of event description + causal explanation with corresponding start and end times. Video durations vary from 19.2 to 58.4 seconds, with an average of 37.6 seconds and a median of 40.1 seconds. Nearly 43.7\% of total queries contain 11-15 words in the benchmark. Figure \ref{fig:bdd-tg-stats} shows statistical information for BDD-TG by video-duration intervals and query lengths.    
\label{sec:BDD_TG}
\begin{figure*}[t]
    \centering
    \includegraphics[width=\textwidth]{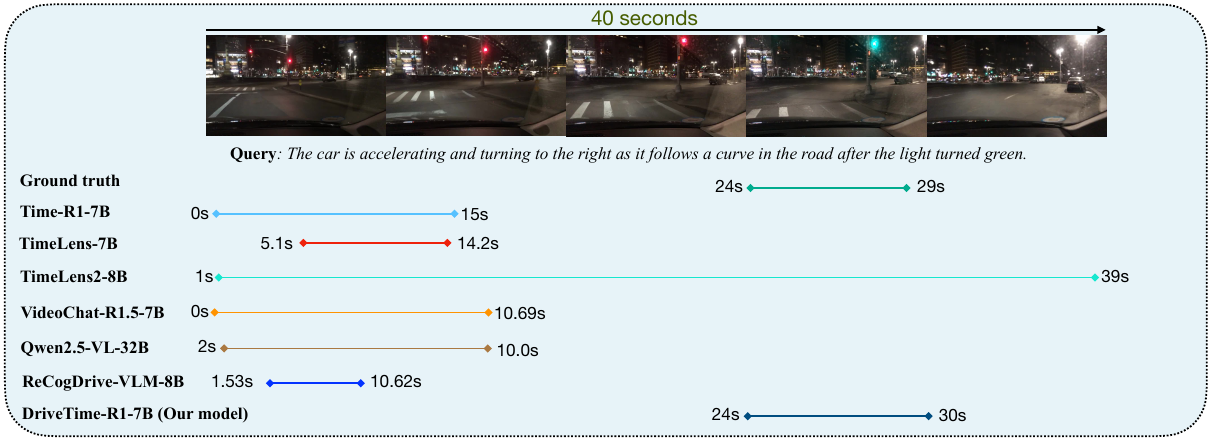}
    \caption{Performance of the compared VLMs for grounding a right-turn scene}
    \label{fig:qual-right-turn}
\end{figure*}
\begin{figure*}[t]
    \centering
    \includegraphics[width=\textwidth]{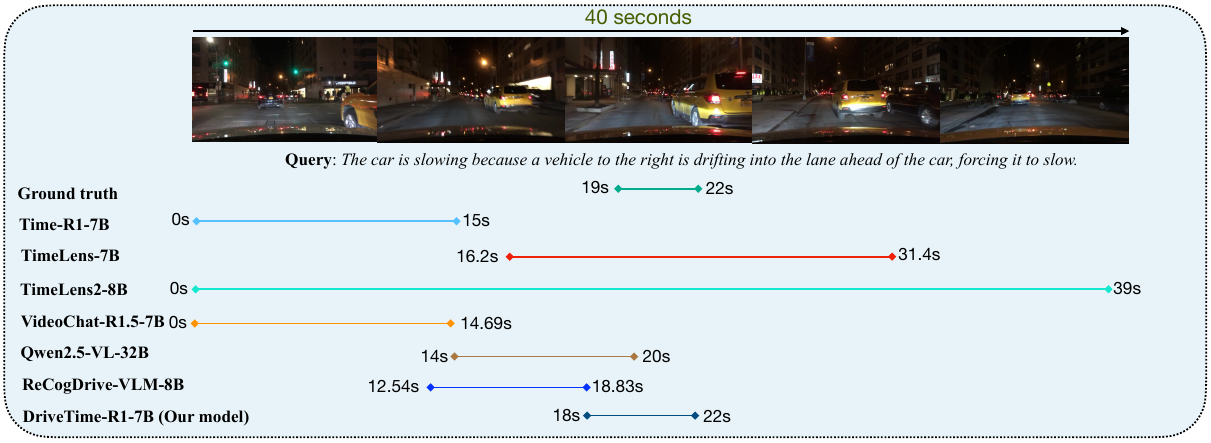}
    \caption{Performance of the compared VLMs for grounding a lane-cutting scene}
    \label{fig:qual-lane-cutting}
\end{figure*}
\begin{figure*}[t]
    \centering
    \includegraphics[width=\textwidth]{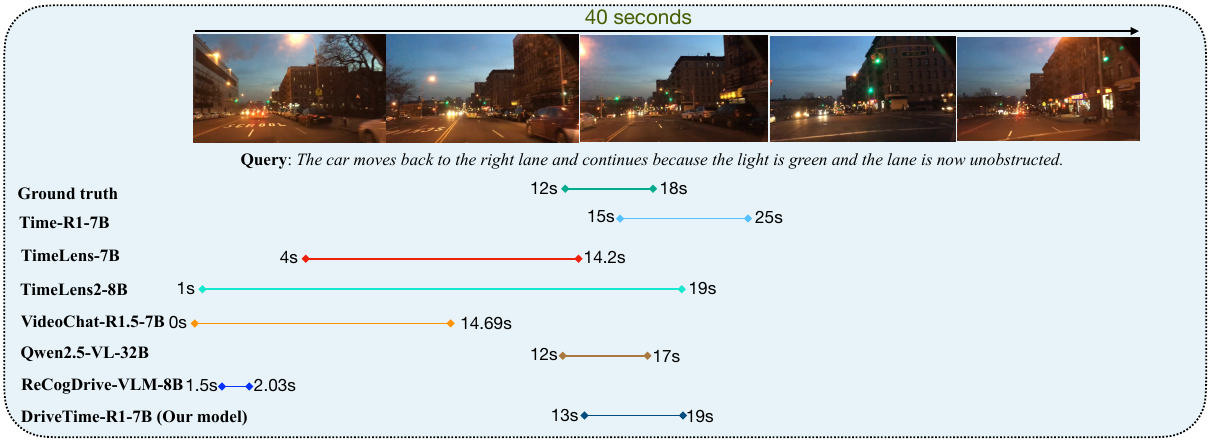}
    \caption{Performance of the compared VLMs for grounding a lane-changing scene}
    \label{fig:qual-lane-changing}
\end{figure*}
\section{Future Directions}
Our paper introduces DriveTime-R1, the first VLM tailored to temporal grounding in autonomous driving, alongside BDD-TG, a benchmark for evaluating this capability. Meanwhile, our study highlights temporal event localization as a critical yet underexplored capability of autonomous driving VLMs. We present a few prospective directions that could bridge the gaps in the state of the art:

\begin{itemize}
    \item \textbf{Alternative boundary reward design:} We could explore alternative boundary representations based on event duration, as well as alternative dense boundary rewards such as L1 distance, to encourage both interval overlap and precise boundaries. 
    \item \textbf{Robustness against adversarial queries}: We argue that autonomous driving VLMs must be robust to human-adversarial queries for temporal grounding when an event is absent, but a temporal grounding query is still prompted. For example, assume a query ``The car makes a U-turn as the traffic sign allows" is entered; however, actually there is \textit{no} such driving footage in the video. This issue must be addressed in both the temporal grounding benchmark and via adversarial training of target VLMs. 

    \item  \textbf{Longer videos with adaptive frame sampling}: As our training and evaluation videos are relatively short (under a minute), we need to test whether the model can localize driving events in several minutes of traffic footage using adaptive frame sampling. 
 
    \item \textbf{Grounding in adverse weather conditions}: We also plan to evaluate our temporal grounding VLM under adverse (e.g., foggy, rainy) weather conditions to assess the robustness of its joint perception and temporal localization ability in such scenarios.   
\end{itemize}
\section{More qualitative examples}
Figures \ref{fig:qual-right-turn}, \ref{fig:qual-lane-cutting}, and \ref{fig:qual-lane-changing} compare the temporal grounding results of DriveTime-R1 and the compared VLMs on right-turn, lane-cutting, and lane-changing scenes, respectively.

\end{document}